\documentclass[sigconf,nonacm,balance=false]{acmart}

\setcopyright{none}
\renewcommand\footnotetextcopyrightpermission[1]{}

\usepackage{booktabs}
\usepackage{tikz}
\usepackage{enumitem}
\usepackage{float}
\usetikzlibrary{arrows.meta}
\definecolor{marC}{HTML}{2B6CB0}       % MARO (the key series)
\definecolor{regC}{HTML}{DD6B20}       % registration only (anchor off)
\definecolor{rzC}{HTML}{2E8B57}        % Radarize
\colorlet{kissC}{black!45}             % KISS-ICP and other grey context curves
\colorlet{refC}{black}                 % reference (drawn dashed)
\colorlet{camC}{black!20}              % camera reference (self-collected loops)
\definecolor{occC}{HTML}{1A365D}       % occupancy (navy)
\definecolor{famA}{HTML}{C53030}       % wall family 1
\definecolor{famB}{HTML}{2C7A7B}       % wall family 2
\colorlet{inkL}{black!60}
\tikzset{
  paperfig/.style={>={Stealth[length=1.5mm,width=1.2mm]}, line width=0.45pt, font=\fontsize{9}{10.8}\selectfont},
  frm/.style={draw=black!45, line width=0.4pt},
  grd/.style={draw=black!9, line width=0.3pt},
  tck/.style={inner sep=0pt, text=black!70, font=\fontsize{9}{10.6}\selectfont},
  lbl/.style={inner sep=1pt, text=inkL, font=\fontsize{9}{10.8}\selectfont, align=center},
  txt/.style={inner sep=0.8pt, font=\fontsize{9}{10.8}\selectfont, align=center},
  hdr/.style={inner sep=1pt, font=\fontsize{9.5}{11.4}\selectfont, align=center},
  tag/.style={fill=white, fill opacity=0.85, text opacity=1, inner sep=0.6pt, rounded corners=0.6pt, font=\fontsize{8}{9.4}\selectfont, align=center},
}

\title{MARO: Bounding Heading Drift in Single-Chip\\Radar Odometry with Indoor Walls}

\author{Tingwei Chen, Yunxiao Shi, Pengshuo Li, Yingqi Wang, Min Xu}

\begin{document}

\begin{abstract}
Single-chip millimeter-wave radars keep working in smoke, dust and darkness, but their odometry drifts, mostly in heading. Doppler measures translation but not rotation, so heading is integrated from frame-to-frame rotations and its error grows without bound. Existing systems add an inertial measurement unit (IMU) or remove the accumulated error afterwards through loop closure.
We observe that indoor walls provide a heading reference that does not drift. Most indoor buildings are laid out along two orthogonal wall directions, so a scan that sees such walls measures the heading up to a $90^\circ$ ambiguity. In three test buildings of the IQ1M dataset, $91\%$ of the lidar frames show such walls.
We present MARO (Manhattan-Anchored Radar-only Odometry). MARO estimates the wall direction from a learned bird's-eye-view occupancy scan, selects one of the four candidate headings with yaw-only registration of the same scan, and corrects the registered heading with a gain that tapers to zero at the ambiguity boundary, so no inertial sensor is needed.
On 18 held-out traces of the IQ1M dataset, MARO reaches $1.56$\,m averaged over $20$ runs, compared with $6.40$\,m without the wall reading, and its median heading error stays below $4^\circ$ over $250$\,m. The same anchor lowers the error of the released Radarize pipeline from $0.86$ to $0.52$\,m and that of radar-inertial odometry from $1.30$ to $0.93$\,m. On twelve loops recorded on our own platform and processed zero-shot, MARO has a median drift of $3.4\%$ of the path, compared with $8.0\%$ for Radarize.

\end{abstract}



\maketitle

\section{Introduction}

Millimeter-wave radar keeps working in smoke, dust and darkness, which makes it
a natural choice for indoor ego-motion estimation where cameras and lidar
degrade. A single-chip radar is the low-cost form of this sensor and the
hardest one for odometry. Its eight-element virtual aperture has a beamwidth of
about $14^\circ$, and thresholding its spectrum leaves a few dozen sparse,
sidelobe-contaminated detections per frame. For planar motion the Doppler
velocity of a static point is independent of the yaw rate, so Doppler measures
translation and the heading has to come from elsewhere. Heading also accounts for most of the error. On the IQ1M dataset~\citep{grt2025}, giving yaw-only radar
registration the reference heading lowers its position error from $6.04$ to
$0.81$\,m in one run.

Existing methods obtain that heading in one of two ways. Radar-inertial odometry
(RIO)~\citep{doer2020,kramer2020radarinertial,doer2022xrio,unrio2026,harlow2024new}
takes the orientation from an inertial measurement unit (IMU) and the ego
velocity from the radar, by Doppler least squares~\citep{kellner2013} or a
learned regressor~\citep{grt2025,unrio2026}. It needs a second sensor, synchronized and
calibrated against the radar, and its gyroscope integrates heading, so the
error still grows with distance. Yaw-aided RIO~\citep{doer2021yaw} adds the Manhattan
directions of the building as a heading update and selects their
$90^\circ$ ambiguity with the inertial heading. Radar-only odometry integrates
frame-to-frame rotation from scan registration or a learned rotation
estimator. Learning geometry from the raw spectrum recovers much more detailed indoor
structure than a detection list~\citep{radarize2024,radarhd2023,sddiff2025}, but
the integrated heading accumulates a random walk. The best-performing system of this kind removes it with a loop-closing mapping back end~\citep{radarize2024}.
To our knowledge, no existing radar odometry obtains an absolute heading from
building structure without an inertial sensor, as the comparison in
Appendix~\ref{app:related} details.

\begin{figure*}[t]
\centering
\includegraphics[width=\textwidth]{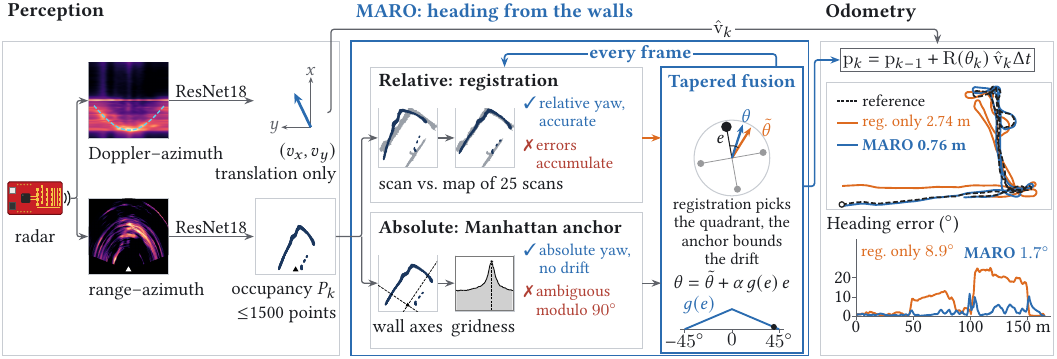}
\caption{MARO overview, with data from IQ1M trace morrison.2.fwd.}
\label{fig:overview}
\end{figure*}

Our key insight is that the radar can resolve the ambiguity of a structural
heading by itself. Most indoor buildings are laid out along two orthogonal wall
directions. In $91\%$ of the lidar frames of the three IQ1M test buildings, the
walls in view cluster around two orthogonal axes, as \S\ref{sec:motivation}
measures. In such a frame the wall direction in a scan determines the heading
modulo $90^\circ$ with an error that does not grow. Yaw-only registration of the same scan against a map
of recent scans stays consistent over the few frames between readings, so it
selects which of the four candidate directions is the heading. We build
\textbf{MARO} (Manhattan-Anchored Radar-only Odometry)
on this combination of two heading cues, outlined in Fig.~\ref{fig:overview}. A learned bird's-eye-view (BEV) occupancy scan feeds both a
Manhattan anchor, which estimates the wall direction by a gridness search, and
the registration, and translation comes from the Doppler ego velocity. Both
channels require the walls to be clearly visible, which learned occupancy provides and a
detection list does not. The network that produces the occupancy and the
velocity estimator are interchangeable.

This combination raises a second problem. The anchor's disagreement with the
registered heading is wrapped to $\pm45^\circ$. A reading near the wrap
boundary is equally close to two quadrants, so a correction of fixed gain can
drive the heading into the wrong quadrant, and it does not return. MARO
fuses the two channels with a gain that tapers to zero at the boundary, and the
wrap geometry determines the taper half-width at $45^\circ$. Without the taper the
worst IQ1M trace has three times the error, $13.60$\,m compared with $4.56$\,m with the taper.

On 18 held-out IQ1M traces in three unseen buildings, MARO reaches $1.56$\,m
averaged over $20$ runs. The same chain without the
anchor reaches $6.40$\,m and the retrained Radarize odometry $8.40$\,m. On Radarize,
replacing only the heading module of the released pipeline lowers its error
from $0.864$ to $0.523$\,m, and on IQ1M, with an IMU, the same anchor lowers the error of
radar-inertial odometry from $1.30$ to $0.93$\,m. On twelve loops ($1.3$\,km) recorded on our
own single-chip platform and processed zero-shot, MARO has a median drift of $3.4\%$ of the path, compared with $7.2\%$ without the
anchor and $8.0\%$ for Radarize. Our contributions are summarized as follows.
\begin{itemize}
\item A measurement study on public single-chip radar data showing that heading
dominates the error of radar-only odometry, that integrated heading drifts, and
that indoor walls provide an orthogonal reference in most frames of the IQ1M
test buildings,
measured in \S\ref{sec:motivation}.
\item MARO, a radar-only heading estimator that obtains an absolute heading from
the wall directions in learned occupancy and selects its quadrant with
registration of the same scan, fused by a boundary-tapered gain derived from
the wrap geometry, with an analysis of why the fused heading error stops
growing, presented in \S\ref{sec:formulation} and \S\ref{sec:design}.
\item An evaluation on the two public indoor single-chip radar corpora, as a
drop-in heading module for the released Radarize pipeline, a Kalman filter and
radar-inertial odometry, and zero-shot on our own platform, together with a stress test
of the anchor under removed and skewed walls, reported in \S\ref{sec:eval}.
\end{itemize}

\section{Background and Motivation}
\label{sec:motivation}

\begin{figure*}[t]\centering
\includegraphics[width=\textwidth]{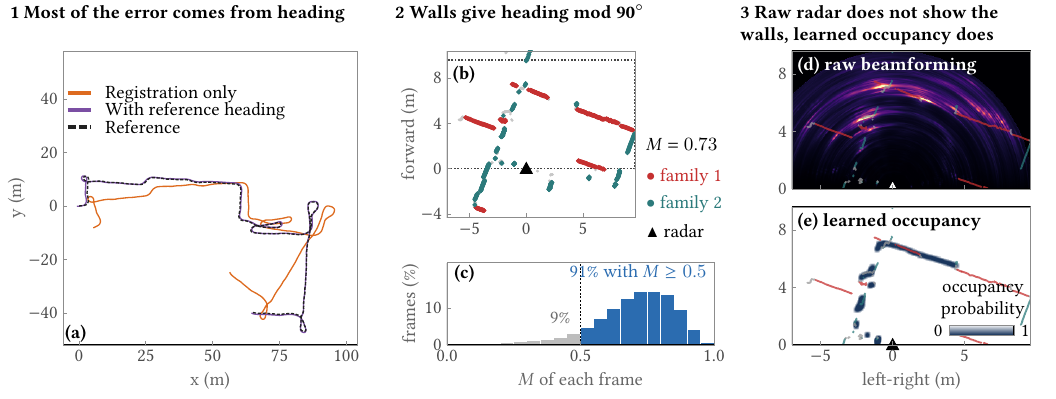}
\caption{Three measurements on IQ1M: trajectories with and without the reference heading (a), wall orthogonality (b, c), and walls in raw and learned images (d, e).}
\label{fig:motivation}
\end{figure*}

\subsection{Heading from a Single-Chip Radar}
\label{sec:bg:physics}
A single-chip FMCW radar measures the range, the radial velocity and the
azimuth of each reflector in its field of view. Let $r$ be the range of a static point and $\vartheta$ its bearing, the azimuth at which the sensor observes it. The range and bearing rates satisfy
\begin{equation}
\begin{aligned}
\dot r &= -\left(v_x\cos\vartheta+v_y\sin\vartheta\right),\\
\dot\vartheta &= \tfrac{1}{r}\left(v_x\sin\vartheta-v_y\cos\vartheta\right)-\omega,
\end{aligned}
\label{eq:kin}
\end{equation}
where $(v_x,v_y)$ is the platform's ego velocity in its body frame and $\omega$
its yaw rate. The Doppler measurement $\dot r$ is independent of $\omega$, so a
scan with sufficient angular diversity constrains planar translation and leaves
the yaw rate unobserved. The yaw rate appears only in the bearing rate, which
an eight-element aperture with a beam of about $14^\circ$ resolves poorly, so
the heading needs an independent source. The heading also accounts for most of the
position error. In one run on the 18 held-out IQ1M traces described in \S\ref{sec:setup}, yaw-only radar
registration with a learned Doppler velocity reaches $6.04$\,m. Replacing its heading with the reference heading, with the velocity unchanged, lowers the
error to $0.81$\,m, so the heading accounts for $87\%$ of it.
Fig.~\ref{fig:motivation}a plots this for one trace, posner.2.fwd.

Indoor walls can serve as such a source. We measured how orthogonal the test scenes
are with the lidar scans that IQ1M records alongside the radar. For each frame
we estimate the normals $\phi_i$ of the lidar wall points, with weights $a_i$, and their four-fold
symmetry $M=|\sum_i a_i\,\mathrm{e}^{j4\phi_i}|/\sum_i a_i$. Multiplying each angle by
four maps two directions $90^\circ$ apart onto the same phase, so $M$ is $1$
for two exactly orthogonal wall families and $0$ for uniformly spread
directions. In the three test buildings, shown in Fig.~\ref{fig:motivation}b,c, the median $M$ is $0.72$ and $91\%$ of
the frames have $M\ge0.5$. The two dominant wall
directions are $90^\circ$ apart to within a median of $2^\circ$, and along a
trace $97.7\%$ of the frames lie within $10^\circ$ of one grid. Measured against this grid, the wall direction in a scan determines the heading modulo $90^\circ$. Each frame that sees the walls re-measures them, so the error does not accumulate.

\subsection{Limitations of Existing Methods}
\label{sec:bg:fail}
Two classes of methods obtain the heading of a radar platform.
\textbf{Radar-inertial odometry}~\citep{doer2020,kramer2020radarinertial,doer2022xrio,unrio2026}
takes the orientation from an IMU and the ego velocity from the radar. Yaw-aided RIO~\citep{doer2021yaw} adds the Manhattan wall directions as a
heading update. \textbf{Radar-only odometry} integrates frame-to-frame rotation
from scan registration~\citep{vizzo2023kiss} or a learned rotation
network~\citep{radarize2024}. We identify four limitations.

\textbf{L1. Quadrant from an inertial sensor.} Radar-inertial odometry takes
the heading from the IMU. In yaw-aided RIO the wall normal itself depends on the predicted heading. It is the bearing of the single static detection
closest to the grid the filter predicts, so without an inertial heading the reading has no independent reference, which \S\ref{sec:abl} tests.

\textbf{L2. Drift of the integrated heading.} A gyroscope, scan registration
and a learned rotation network all sum frame-to-frame increments
$\hat\Delta_k=\Delta_k+u_k$, so the heading error
$\varepsilon_k=\varepsilon_0+\sum_{j\le k}u_j$ is an integrator without feedback. For zero-mean uncorrelated increment errors its variance grows
linearly with time. On IQ1M the median heading error of registration alone
grows from $8.6^\circ$ in the first $50$\,m to $23.9^\circ$ in the $200$--$250$\,m window, as \S\ref{sec:drift} reports. Radarize, the best-performing radar-only system, removes this
drift with a loop-closing mapping back end~\citep{radarize2024}, which needs a
revisit.

\textbf{L3. Walls unresolved in detections.} Thresholding the spectrum leaves a
few dozen detections per frame, and KISS-ICP on such detections reaches $17.2$\,m on IQ1M in Table~\ref{tab:iq1m}. Beamforming alone, meaning the MVDR range--azimuth spectrum combined with Doppler beam sharpening, forms an image in which about $31\%$ of the strongest energy lies behind or beside the walls the lidar measures, that is, in multipath ghosts, as in Fig.~\ref{fig:motivation}d. Occupancy learned
from the raw spectrum recovers the walls~\citep{radarhd2023,radarize2024} and reduces the ghost energy to about $3\%$ in Fig.~\ref{fig:motivation}e. It has been applied to mapping and registration, and no method has used it as an absolute
heading reference.

\textbf{L4. Ambiguity of a structural reading.} The wall direction yields the
heading only modulo $90^\circ$, so a heading taken from it alone can jump
between quadrants.

\subsection{Design Insights}
\label{sec:bg:insights}
Radar-inertial odometry resolves the structural ambiguity with an inertial
sensor, and radar-only odometry has no absolute heading reference. Four design
insights address these limitations.
\begin{itemize}
\item \textbf{D1, a Manhattan anchor on learned occupancy} (L2, L3). A gridness
search over the whole learned occupancy scan returns the wall direction without correspondences or a prior. It yields an absolute heading reading in every frame whose scan resolves orthogonal walls. The occupancy follows prior learned
front ends~\citep{radarhd2023,radarize2024}, and the network that produces it
is interchangeable.
\item \textbf{D2, the quadrant from registration} (L1, L4). Yaw-only
registration of the same scan against a map of recent scans stays consistent
between readings and selects the quadrant without an inertial sensor.
\item \textbf{D3, a boundary-tapered fusion} (L4). A correction whose gain
vanishes at the wrap boundary does not push the heading across that boundary,
and the wrap geometry determines its half-width at $45^\circ$.
\item \textbf{D4, the anchor as a heading module} (L1, L2). The anchor is a
heading measurement, so it can correct estimators that integrate heading. We
show this for the released Radarize pipeline, a Kalman filter, and gyroscope
heading.
\end{itemize}

\section{Problem Formulation}
\label{sec:formulation}

\textbf{Setting.} At radar frame $k$ the platform has the planar pose
$(x_k,y_k,\theta_k)$, where $(x_k,y_k)$ is its position and $\theta_k$ its
heading, the angle its forward axis makes in the world frame. The world frame is the frame of the first scan. Each frame supplies an ego velocity estimate
$\hat{\mathbf v}_k$, which Doppler constrains by Eq.~\eqref{eq:kin}, and an occupancy scan $P_k$ that is a set of points in the body frame. Position follows by
integrating $\hat{\mathbf v}_k$ rotated by $\theta_k$, so the remaining problem is to estimate the
heading. We assume planar motion, static walls, and walls of a trace that share
one Manhattan grid of direction $\varphi_0$ in the world frame,
as measured in \S\ref{sec:bg:physics}.

\textbf{Two heading measurements.} Registration of $P_k$ against earlier scans
yields a heading increment $\hat\Delta_k=\Delta_k+u_k$, where $\Delta_k$ is the
true increment and $u_k$ its error. The anchor provides the wall direction
$\varphi_k^\star\in[0^\circ,90^\circ)$ of $P_k$ in the body frame, which relates
to the heading as
\begin{equation}
\varphi_0-\varphi_k^\star \equiv \theta_k + w_k \pmod{90^\circ},
\label{eq:anchor}
\end{equation}
with reading error $w_k$. A reading therefore defines four candidate headings
$90^\circ$ apart. Given the registered heading $\tilde\theta_k$, the nearest
candidate is selected through the wrapped innovation
\begin{equation}
e_k = \mathrm{w}_{90}\!\big((\varphi_0-\varphi_k^\star)-\tilde\theta_k\big)\in[-45^\circ,45^\circ),
\label{eq:innov}
\end{equation}
where $\mathrm{w}_{90}$ wraps an angle to $[-45^\circ,45^\circ)$.

\textbf{Fusion and the taper.} The fused heading corrects the registered one by
\begin{equation}
\theta_k = \tilde\theta_k+\alpha_f\,g(e_k)\,e_k,\qquad g(e)=\max\!\big(0,\,1-|e|/h\big),
\label{eq:fuse}
\end{equation}
with gain $\alpha_f$ and taper half-width $h$. Because $e_k$ is wrapped, a
reading just past $+45^\circ$ becomes one just past $-45^\circ$, the adjacent
quadrant. First, for the correction to be continuous across this boundary, so that
reading noise cannot reverse it, $g(\pm45^\circ)$ must vanish, which requires
$h\le45^\circ$. With $h>45^\circ$ a reading at the boundary pushes the heading
by $\alpha_f(1-45^\circ/h)\,45^\circ$ toward whichever quadrant the noise
selects, and can carry it into the wrong one. Second, for every error inside the
quadrant to be pulled back, $g$ must be positive on $(-45^\circ,45^\circ)$,
which requires $h\ge45^\circ$. With $h<45^\circ$ errors in $[h,45^\circ)$
receive no correction, and registration drift can carry them across the
boundary. Only $h=45^\circ$ satisfies both. The correction is then zero at
$e=0$, the stable point, and at $e=\pm45^\circ$, so a reading at the boundary
causes no correction, and a quadrant slip needs registration drift or a persistently
biased reading to carry the error there. The linear taper is the
simplest shape with these zeros. It discounts large residuals like the redescending weights of robust estimators. Here the wrap geometry sets the zero, whereas those estimators set it by a noise scale.

\textbf{Error dynamics.} Write $\varepsilon_k$ for the heading error. Taking
$u_k$ and $w_k$ as zero-mean, white and independent with variances
$\sigma_u^2$ and $\sigma_w^2$, $\varphi_0$ as exact, the gain as the constant
$\alpha_f$, and errors small enough that the wrap is inactive,
Eq.~\eqref{eq:fuse} gives
\begin{equation}
\varepsilon_k=(1-\alpha_f)\,(\varepsilon_{k-1}+u_k)+\alpha_f w_k .
\label{eq:recur}
\end{equation}
Without the anchor the leading coefficient is one, and the recursion is an
integrator whose variance grows as $k\,\sigma_u^2$ however small $\sigma_u$ is.
With it the coefficient is $1-\alpha_f<1$: past error is forgotten with a time
constant of about $1/\alpha_f$ frames, and the variance settles at
$[(1-\alpha_f)^2\sigma_u^2+\alpha_f^2\sigma_w^2]/[\alpha_f(2-\alpha_f)]$. The
bound rests on the anchor being absolute, not on it being precise. A reading
far noisier than registration still keeps the error bounded, because it re-measures
the same walls whenever it reads them. Reading errors that persist over several frames,
as beside a curved wall, act as a slowly varying bias. They raise the level but
leave the recursion bounded, and a small gain limits how far they move the
heading. The gain sets a trade-off between the two errors. A larger
$\alpha_f$ removes registration drift faster but lets a single bad reading move
the heading further, and since a reading near the boundary can cross into the
adjacent quadrant, from which the heading does not recover, a small gain is
preferred.

\textbf{Testable predictions.} The analysis predicts four effects.
\S\ref{sec:drift} tests P1 and P2, and \S\ref{app:params} tests P3 and P4.
\begin{itemize}
\item \textbf{P1, a bounded error.} With the anchor the heading error stops
growing with distance, while for registration alone it keeps growing.
\item \textbf{P2, short-term accuracy unchanged.} The anchor removes slow
drift only, so the rotation error over short segments stays that of
registration.
\item \textbf{P3, a half-width of $45^\circ$.} A half-width below $45^\circ$
leaves errors near the boundary uncorrected and one above pushes the heading
across it, so both raise the error of the worst traces.
\item \textbf{P4, a gain bounded on both sides.} A small gain removes
registration drift slowly and a large one lets a single reading cross a
quadrant boundary, so the error rises at both ends of the gain range.
\end{itemize}

\section{MARO Design}
\label{sec:design}
Fig.~\ref{fig:overview} shows the pipeline of MARO. At each frame the learned
front end of \S\ref{sec:frontend} turns the range--azimuth spectrum into the occupancy scan $P_k$, and the ego velocity of \S\ref{sec:translation} updates the position.
Registration of $P_k$ against a rolling map, described in \S\ref{sec:reg}, refines
the heading, the Manhattan anchor of \S\ref{sec:anchor} estimates the wall
direction of $P_k$, and the tapered fusion of \S\ref{sec:fusion},
Eq.~\eqref{eq:fuse}, combines the two. The scan $P_k$ is then inserted into the map at the fused pose. \S\ref{sec:module} applies the anchor
to other heading estimators.

\subsection{Learned Occupancy Front End}
\label{sec:frontend}
\begin{figure*}[t]
\centering
\includegraphics[width=\textwidth]{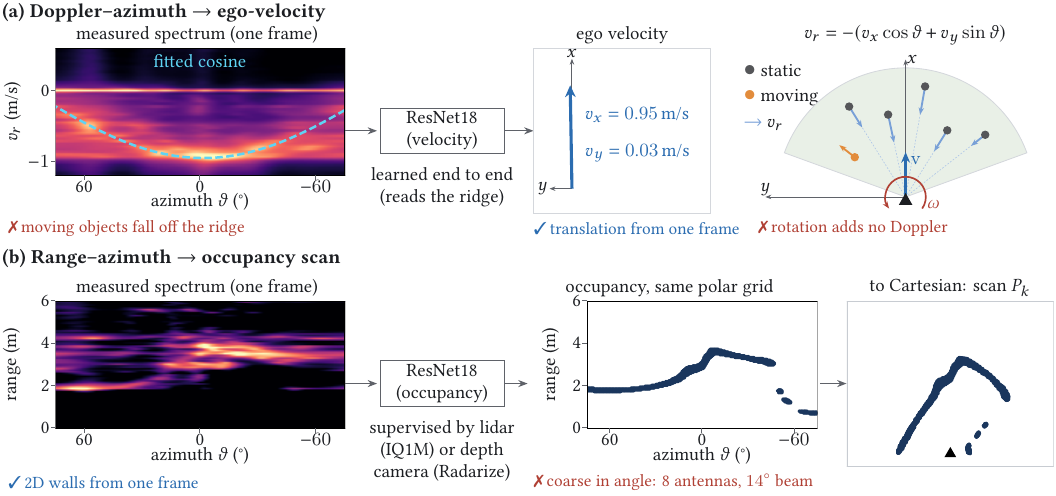}
\caption{The two spectra of one frame and what each network estimates from them.}
\label{fig:perception}
\end{figure*}
An encoder--decoder network maps a single-frame range--azimuth spectrum, whose azimuth is super-resolved by minimum-variance distortionless response (MVDR) beamforming over the physical array, to an occupancy probability on the sensor's native polar grid. The encoder is a ResNet18~\citep{he2016resnet} and three upsampling stages with skip connections from the encoder follow. Cells above a fixed probability,
converted to Cartesian coordinates, form the BEV scan $P_k$,
shown in Fig.~\ref{fig:perception}b.

\subsection{Translation}
\label{sec:translation}
Translation comes from the ego velocity, which any estimator can supply. On
IQ1M we regress $(\hat v_x,\hat v_y)$ with a ResNet18 whose convolutions wrap around
the periodic Doppler axis. Its input is the Doppler--azimuth spectrum,
whose static returns lie on one cosine ridge set by that velocity, as in Fig.~\ref{fig:perception}a. On Radarize we use the released velocity, and a
classical Doppler least-squares velocity works nearly as well on IQ1M, except on
one trace near the quadrant boundary, as \S\ref{sec:abl} reports.
The velocity, rotated by the fused heading, is integrated to update the
position. Registration changes only the heading. Doppler already constrains translation through Eq.~\eqref{eq:kin}, and allowing registration to
adjust position would only add noise.

\subsection{Scan-to-Map Registration}
\label{sec:reg}
Heading is first propagated by a constant-turn prior that reapplies the
previous frame's increment, $\bar\theta_k=\theta_{k-1}+(\theta_{k-1}-\theta_{k-2})$.
It is then refined against a rolling map $\mathcal{M}_k$. The map holds the most recent $N$ scans placed in the world frame at their estimated poses, and the oldest is dropped as each new scan is inserted. This gives registration a denser and steadier reference than any single scan. The refinement solves
\begin{equation}
\delta_k^\star = \arg\min_{|\delta|\le\delta_{\max}}
\mathrm{C}_{\tau}\!\big(P_k(\bar\theta_k{+}\delta),\,\mathcal{M}_k\big),
\label{eq:chamfer}
\end{equation}
where $P_k(\theta)$ is the scan placed at the current position with heading
$\theta$, $\mathrm{C}_\tau(P,\mathcal{M})=|P|^{-1}\sum_{p\in P}\min\!\big(d(p,\mathcal{M}),\tau\big)$,
and $d(p,\mathcal{M})$ is the distance from $p$ to the nearest map point.
The refined heading is $\tilde\theta_k=\bar\theta_k+\delta_k^\star$.
A scan point with no counterpart in the map contributes $\tau$ however far away it lies, so it shifts the score by a constant and does not change the location of the minimum. 
The minimum is found by grid search over the bounded window with parabolic refinement.

\subsection{Manhattan Anchor}
\label{sec:anchor}
\begin{figure}[t]\centering
\includegraphics[width=\columnwidth]{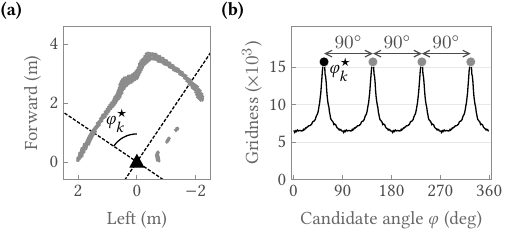}
\caption{The wall anchor: a learned scan with its wall axes (a) and its gridness over a full turn (b).}
\label{fig:anchor}
\end{figure}

The wall direction of the current scan is estimated by a gridness search,
\begin{equation}
\varphi_k^\star=\arg\max_{\varphi\in[0,90^\circ)}\;
\textstyle\sum_b n_x(\varphi)_b^2+\sum_b n_y(\varphi)_b^2,
\label{eq:gridness}
\end{equation}
where the scan is derotated by the candidate angle $\varphi$, its points are
projected onto the $x$ and $y$ axes, and $n_x,n_y$ are the histograms of the
two projections with $b$ indexing the bins. When the derotation brings the walls
parallel to the axes the projected points concentrate into few bins, the sum
of squared counts peaks, and $\varphi_k^\star$ is the wall direction. Every
wall shares this direction, so the estimate needs no correspondences between
scans, and a scan with too few points produces no heading estimate.
Fig.~\ref{fig:anchor} illustrates the search.

\subsection{Complementary Fusion}
\label{sec:fusion}
The fusion applies Eq.~\eqref{eq:fuse} with the half-width $h=45^\circ$
derived in \S\ref{sec:formulation}. The innovation of Eq.~\eqref{eq:innov}
compares the registered heading with the anchor-implied heading
$\varphi_0-\varphi_k^\star$, where the Manhattan reference $\varphi_0$ is frozen
as the median of the first anchor estimates of the trace. A frame without a
reading keeps the registered heading. Registration is the more accurate channel
frame to frame, so the anchor enters with a small gain $\alpha_f$.

\subsection{The Anchor as a Heading Update}
\label{sec:module}
The anchor reading is a heading measurement, so it also corrects estimators
that integrate heading in other ways. In a pipeline that integrates a learned or
inertial rotation, such as Radarize, Eq.~\eqref{eq:fuse} replaces the
registered heading with the integrated one. In an extended Kalman filter the
reading enters as a scalar yaw update with residual $\rho_k$. The residual is the innovation of Eq.~\eqref{eq:innov} evaluated at the predicted heading. The noise standard deviation is $\sigma_a/(1-|\rho_k|/45^\circ)$, inflated by the same taper, so a reading
at the wrap boundary is given zero weight.

\section{Evaluation}
\label{sec:eval}
\S\ref{sec:setup} gives the setup. \S\ref{sec:iq1m} and \S\ref{sec:rdz}
report the accuracy on the two public corpora, the latter testing D4, the anchor as a
heading module of the released Radarize pipeline, and \S\ref{sec:deploy}
validates MARO zero-shot on our own platform. \S\ref{sec:drift} tests the
predictions P1 and P2, \S\ref{sec:robust} the range of structure the anchor of
D1 supports, \S\ref{sec:abl} the components of D1 and D2, \S\ref{app:params}
D3 through the predictions P3 and P4, and \S\ref{sec:plugin} D4, the anchor on other heading
sources with and without an IMU.

\begin{table*}[t]\centering
\caption{IQ1M test odometry in one run, ATE (RMSE) in meters; 20-run means in \S\ref{sec:iq1m}. mor: morrison, pos: posner.}
\label{tab:iq1m}
{\normalsize
\setlength{\tabcolsep}{2pt}
\begin{tabular*}{\linewidth}{@{\extracolsep{\fill}}l ccccc c l ccccc}
\toprule
\multicolumn{6}{c}{\textit{Forward-facing}} && \multicolumn{6}{c}{\textit{Lateral-facing}} \\
\cmidrule(lr){1-6}\cmidrule(lr){8-13}
Trace & KISS-ICP & reg.\ only & anch.\ only & Radarize & MARO && Trace & KISS-ICP & reg.\ only & anch.\ only & Radarize & MARO \\
\midrule
cfa.1.fwd & 9.9 & 0.77 & 0.46 & 4.79 & \textbf{0.41} && cfa.1.lat & 6.5 & 2.39 & 4.70 & 4.38 & \textbf{1.44} \\
cfa.3.fwd & 12.9 & 6.05 & 27.93 & 8.84 & \textbf{1.13} && cfa.3.lat & 11.8 & 9.21 & 11.39 & 9.77 & \textbf{4.56} \\
cfa.a.fwd & 27.3 & 2.06 & 27.12 & 3.01 & \textbf{0.82} && cfa.a.lat & 21.7 & 16.82 & 21.29 & 9.55 & \textbf{3.08} \\
mor.1.fwd & 21.7 & 2.79 & 9.51 & 5.25 & \textbf{0.59} && mor.1.lat & 11.0 & 5.60 & 16.07 & 13.78 & \textbf{1.52} \\
mor.2.fwd & 15.5 & 2.74 & 14.08 & 3.93 & \textbf{0.76} && mor.2.lat & 7.5 & 9.48 & 9.93 & 4.84 & \textbf{1.18} \\
pos.1.fwd & 24.7 & 9.86 & 39.72 & 7.16 & \textbf{1.34} && pos.1.lat & 24.8 & 11.87 & 33.11 & 13.90 & \textbf{1.94} \\
pos.2.fwd & 18.1 & 7.10 & 16.39 & 6.71 & \textbf{0.48} && pos.2.lat & 14.1 & 5.10 & 18.48 & 16.20 & \textbf{1.29} \\
pos.3.fwd & 20.0 & 3.48 & 0.88 & 2.63 & \textbf{0.81} && pos.3.lat & 14.9 & 3.30 & 7.34 & 12.80 & \textbf{1.44} \\
pos.a.fwd & 29.3 & 3.60 & 8.09 & 2.93 & \textbf{1.63} && pos.a.lat & 17.2 & 6.56 & 24.98 & 20.71 & \textbf{2.49} \\
\midrule
\textit{Mean (9 traces)} & 19.9 & 4.27 & 16.0 & 5.03 & \textbf{0.89} && \textit{Mean (9 traces)} & 14.4 & 7.81 & 16.4 & 11.8 & \textbf{2.10} \\
\multicolumn{13}{c}{\textit{Mean over all 18 traces:} KISS-ICP 17.2, registration only 6.04, anchor only 16.19, Radarize 8.40, MARO \textbf{1.50}} \\
\bottomrule
\end{tabular*}}
\end{table*}

\begin{figure*}[t]
\centering
\includegraphics[width=\textwidth]{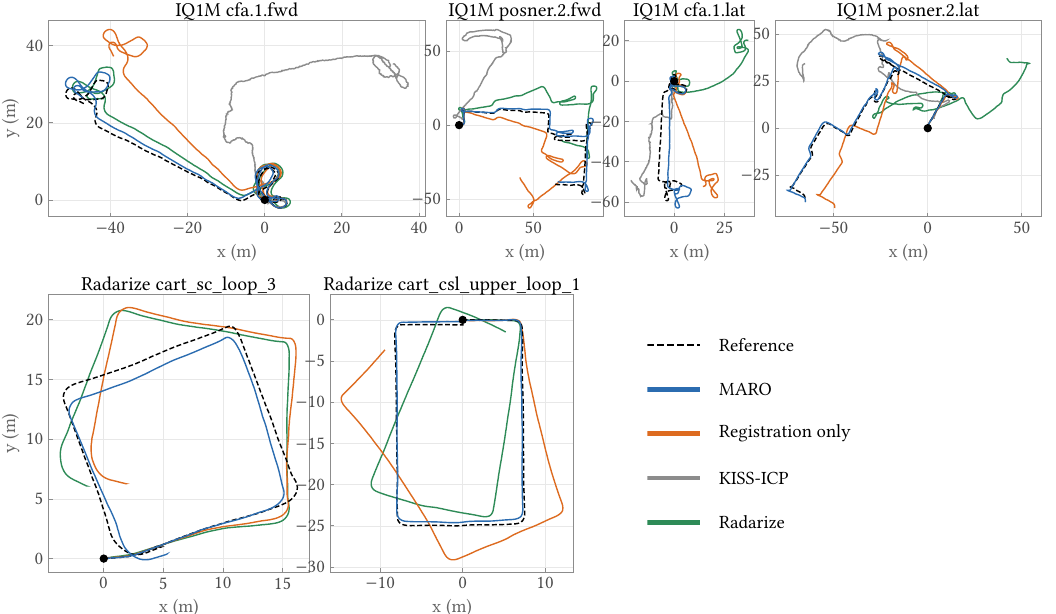}
\caption{Trajectories from a common start on four IQ1M traces (top) and two Radarize sequences (bottom).}
\label{fig:traj}
\end{figure*}

\subsection{Setup}
\label{sec:setup}
\paragraph{Datasets.}
We evaluate on two public single-chip datasets and on twelve loops recorded with our own platform, which \S\ref{sec:deploy} describes.
\textbf{IQ1M}~\citep{grt2025} is a large-scale single-chip corpus with
time-synchronized lidar-SLAM trajectories and lidar occupancy as ground truth.
We use its indoor portion, recorded across $17$ campus buildings.
Three buildings, cfa, morrison and posner, are held out for testing, giving $18$ traces of
$130$--$345$\,m, nine with the radar facing forward (fwd) and nine facing sideways (lat).
\textbf{Radarize}~\citep{radarize2024} provides $124$ sequences over four
buildings, Beckman, CSL, ECE and SC, in its release, together with per-fold weights for every stage of
its pipeline. Both record a TI xWR1843 with the same $3\,$TX$\times4\,$RX virtual array,
and the azimuth row of this array is the eight-element aperture described in \S\ref{sec:bg:physics}. The configurations
differ. IQ1M uses $64$ Doppler chirps over an
unambiguous range of $11.2$\,m at $20$\,Hz, Radarize $32$ over $4.3$\,m at
$30$\,Hz. The range resolutions are comparable, $4.4$\,cm for IQ1M and $4.5$\,cm for Radarize, but
the extent and the velocity resolution differ. The references differ too.
IQ1M supplies a lidar SLAM trajectory with lidar occupancy, and Radarize a
tracking camera with a depth camera.

\paragraph{Run-to-run variation.} On IQ1M, $2.2\%$ of frames have more than $1500$
occupancy points and are reduced to a random subset of $1500$, so MARO is not bit-identical
across seeds. Over $20$ draws it reaches $1.56\pm0.08$\,m on IQ1M, and the tables
report one run, at $1.50$\,m. Without the subsampling the chain reaches $1.47$\,m. The input-editing experiments of \S\ref{sec:robust} and the
innovation-gate comparison in \S\ref{app:params} report the mean ATE, the mean
rather than the RMSE of the per-frame error, over the 16 traces that stay in the
correct quadrant without any edit. The other two traces leave the quadrant without an
edit and would mask its effect. Appendix~\ref{sec:appendix-failure} analyzes them.
The number of traces that leave the quadrant is counted over all 18.

\paragraph{Metrics.} Both corpora score the absolute trajectory error (ATE)
of the translation. This is the per-frame distance between the estimated and
reference positions after a rigid alignment without
scale~\citep{umeyama1991}. The absolute pose
error (APE) of the IQ1M protocol~\citep{unrio2026} is the same translation
metric with the per-frame residual summarized as its root mean square.
We report this form on IQ1M. Radarize~\citep{radarize2024} summarizes
the same residual as its mean and reports rotation as the mean aligned
rotation error in radians. Each table states which summary it uses.

\paragraph{Baselines.} KISS-ICP~\citep{vizzo2023kiss} is the authors'
released implementation. IQ1M publishes raw IQ and no detection list, so
KISS-ICP runs on constant-false-alarm-rate (CFAR) detections built with the
settings described by \citet{unrio2026}, and is reported with its best
parameters from the sweep. On IQ1M, Radarize is that pipeline with its networks retrained
on the IQ1M training buildings by its released recipe: a ResNet18 velocity
network with a mean-squared loss and its ECA-ResNet18~\citep{wang2020eca} rotation network with
the cyclic-consistency loss, each trained for 50 epochs. For each network we
keep the checkpoint with the lowest loss on the test traces, a choice that
favors Radarize. On Radarize, it is the released odometry. Registration only
and anchor only are MARO's two heading channels run alone.

\paragraph{Implementation.} MARO processes every recording frame by frame, in
recording order, as a live sensor stream would arrive. On IQ1M both networks
are trained on the buildings other than the three test buildings, one frame at
a time and without data augmentation. On Radarize the heading chain runs on the
released occupancy and velocity of that pipeline. The occupancy network maps the
MVDR range--azimuth spectrum, computed at $180$ angles in $1^\circ$ steps over
the $11.2$\,m unambiguous range and resampled to $256$ azimuth bins, to a
$256\times256$ occupancy probability. It is supervised by the lidar occupancy
of IQ1M projected into the sensor's polar grid, as in~\citet{radarhd2023,radarize2024}.
The loss is a cross-entropy and a Dice
term weighted per cell in proportion to range, which keeps the dense near field
from dominating the distant cells that carry wall structure. Cells above $0.5$
form $P_k$, at most $1500$ points per frame. The velocity network takes the
$64\times64$ Doppler--azimuth spectrum and is supervised by the ego velocity of
the reference trajectory under a Huber loss with a $0.05$\,m/s threshold, as in
the learned ego-velocity heads of~\citet{grt2025,unrio2026}. The heading chain
holds a rolling map of $N=25$ scans, searches the yaw over
$\delta_{\max}=7^\circ$, and truncates the chamfer at $\tau=0.6$\,m. It freezes
$\varphi_0$ as the median of the first five anchor estimates within the first
$60$ frames, $3$\,s on IQ1M, and produces no heading estimate for a scan with fewer than $30$ points.
It fuses with $\alpha_f=0.10$ and $h=45^\circ$ on both corpora.
\S\ref{app:params} examines these constants.

\paragraph{Run time.} Streamed frame by frame from raw IQ samples, on
one core of an AMD EPYC 9354P and a dedicated NVIDIA L4 GPU, the whole pipeline
processes the trace cfa.1.fwd in $11.8$\,ms per frame on average and at most
$16.9$\,ms, well within the $50$\,ms frame period. The spectra and
both networks take $5.0$\,ms on the GPU and the heading chain $6.8$\,ms on the
CPU.
Without a GPU, on four CPU cores, the front end takes $50$\,ms per frame, so the
pipeline runs at about $18$\,Hz, just under the $20$\,Hz frame rate.

\subsection{Accuracy on IQ1M}
\label{sec:iq1m}

Table~\ref{tab:iq1m} reports the error per trace, and Fig.~\ref{fig:traj} plots
four IQ1M traces and two Radarize sequences, each estimate placed on the
reference's initial pose.
Using radar alone, MARO reaches $1.56\pm0.08$\,m over $20$ runs on traces of
$130$--$345$\,m. The same chain with
registration only reaches $6.40\pm0.20$\,m and the retrained Radarize odometry $8.40$\,m. In the run
of Table~\ref{tab:iq1m} it reaches $1.50$\,m and gives the lowest error of the
radar-only methods on every trace. The difference is in how the heading error grows with distance, plotted in Fig.~\ref{fig:headdist}. Registration alone has no absolute yaw
observation, so its heading error accumulates with distance. MARO
re-measures the walls whenever it sees them, and its error stays bounded.

KISS-ICP estimates the full pose by registering the detection list. On
this sensor the list holds a few dozen points per frame, with walls smeared into arcs by
the $14^\circ$ beam. MARO registers a single angle on learned occupancy and
takes translation from Doppler.

Forward-facing traces average $0.89$\,m and lateral-facing ones $2.10$\,m.
Lateral mounting is the harder geometry. A side-looking aperture sees one wall
family for long stretches, and registration operates on a locally
translation-symmetric map. MARO lowers the lateral error from $7.81$\,m
with registration alone to $2.10$\,m.

\subsection{The Anchor as a Heading Module on Radarize}
\label{sec:rdz}
This comparison holds perception fixed and replaces only the heading route.
Radarize's odometry integrates the outputs of its velocity and rotation
estimators. MARO retains the released velocity and estimates heading by
registration and the Manhattan anchor on the released occupancy, so no network
is retrained and no weight from our IQ1M system is used. Both heading routes
take the released perception as input. The rotation estimator uses its range--azimuth
heatmaps and ours uses the occupancy, which the release supervises with a depth
camera where our IQ1M network uses lidar. The heading chain uses the
same constants on both.

We use the five official folds and the metric of Radarize, averaging the mean
aligned error over the folds. The published Radarize numbers are scored
against a trajectory built by the authors' mapping back end. We score every row
we run against the tracking-camera reference. Under it, the released
odometry, re-run from the authors' checkpoints, gives $0.864$\,m. The other
rows of Table~\ref{tab:radarize} are that paper's own radar-only results,
quoted as published. Swapping the heading route alone lowers the released
odometry's error to $0.523$\,m, and under a planar alignment its rotation error
from $0.157$ to $0.082$\,rad. Both rows integrate the same released velocity,
so translation is unchanged by construction and the position gain comes from the heading. Over the $140$ fold-sequence pairs, which cover
$89$ distinct sequences, MARO has the lower position error on $105$. On
cart\_sc\_loop\_3, shown at bottom left in Fig.~\ref{fig:traj}, the released odometry
reaches $1.97$\,m, registration alone $1.60$\,m, and MARO $0.63$\,m. The SLAM
rows add loop closure and global optimization, which MARO's odometry does not
use.

\begin{table}[t]\centering
\caption{Radarize five-fold test results, mean ATE in meters and mean rotation error in radians. $^{\dagger}$After planar alignment.}
\label{tab:radarize}
{\normalsize
\begin{tabular}{l cc}
\toprule
Method & Pos (m) & Rot (rad) \\
\midrule
\multicolumn{3}{l}{\textit{Against the tracking camera}}\\
Radarize odometry (re-run) & 0.864 & 0.157$^{\dagger}$ \\
\textbf{MARO (ours)}   & \textbf{0.523} & \textbf{0.082}$^{\dagger}$ \\
\midrule
\multicolumn{3}{l}{\textit{As published, against the mapping back end}}\\
Radarize odometry      & 0.805 & 0.366 \\
Scan matching SLAM     & 4.833 & 0.751 \\
Radarize SLAM          & 0.606 & 0.116 \\
\bottomrule
\end{tabular}}
\end{table}

\begin{table*}[t]\centering
\caption{Four heading routes on the released Radarize perception, mean ATE in meters.}
\label{tab:rotctl}
{\normalsize
\setlength{\tabcolsep}{6pt}
\begin{tabular}{l c cc cc cc cc}
\toprule
& & \multicolumn{4}{c}{\textit{Released rotation estimator}} & \multicolumn{4}{c}{\textit{Our yaw-only registration}} \\
\cmidrule(lr){3-6}\cmidrule(lr){7-10}
& & \multicolumn{2}{c}{Radarize} & \multicolumn{2}{c}{$+$ anchor} & \multicolumn{2}{c}{registration only} & \multicolumn{2}{c}{$+$ anchor (MARO)} \\
\cmidrule(lr){3-4}\cmidrule(lr){5-6}\cmidrule(lr){7-8}\cmidrule(lr){9-10}
Group & $n$ & mean & worst & mean & worst & mean & worst & mean & worst \\
\midrule
\multicolumn{10}{l}{\textit{Official folds}}\\
\quad main\_0 & 29 & 1.016 & 7.33 & \textbf{0.569} & 1.33 & 0.751 & 1.60 & 0.580 & \textbf{1.28} \\
\quad main\_1 & 29 & 0.747 & 3.11 & \textbf{0.375} & 1.03 & 0.765 & 2.22 & 0.377 & \textbf{0.86} \\
\quad main\_2 & 28 & 0.850 & 1.52 & 0.730 & \textbf{1.49} & 0.974 & 1.93 & \textbf{0.662} & 1.52 \\
\quad main\_3 & 27 & 0.698 & 3.57 & \textbf{0.393} & \textbf{0.84} & 1.012 & 5.68 & 0.410 & 1.99 \\
\quad main\_4 & 27 & 1.011 & 6.60 & 0.689 & 2.45 & 1.331 & 7.78 & \textbf{0.585} & \textbf{1.10} \\
\midrule
\multicolumn{10}{l}{\textit{By platform, pooled over folds}}\\
\quad robot & 51 & 0.539 & 2.36 & 0.558 & 2.45 & 0.567 & 2.32 & \textbf{0.514} & \textbf{1.52} \\
\quad cart & 45 & 1.142 & 7.33 & \textbf{0.490} & \textbf{1.14} & 1.450 & 7.78 & 0.520 & 1.99 \\
\quad handheld & 44 & 0.959 & 2.32 & 0.603 & 1.38 & 0.916 & 2.39 & \textbf{0.535} & \textbf{1.24} \\
\midrule
\multicolumn{10}{l}{\textit{By building, pooled over folds}}\\
\quad Beckman & 18 & 0.346 & 0.78 & 0.342 & 0.69 & 0.365 & 0.70 & \textbf{0.319} & \textbf{0.69} \\
\quad CSL & 46 & 0.907 & 3.11 & 0.688 & 2.45 & 1.150 & 5.68 & \textbf{0.609} & \textbf{1.52} \\
\quad ECE & 42 & 0.717 & 2.32 & 0.472 & 1.33 & 0.975 & 7.78 & \textbf{0.446} & \textbf{1.24} \\
\quad SC & 34 & 1.264 & 7.33 & \textbf{0.570} & \textbf{1.38} & 1.002 & 5.49 & 0.608 & 1.99 \\
\midrule
\textit{Five-fold} & 140 & 0.864 & 7.33 & 0.551 & 2.45 & 0.967 & 7.78 & \textbf{0.523} & \textbf{1.99} \\
\bottomrule
\end{tabular}}
\end{table*}

\paragraph{Separating the increment source from the anchor.}

The heading route is an increment source plus an absolute reference, and on
this dataset each can be swapped while the perception stays fixed. Two
increment sources are available. One is the released rotation estimator, whose
per-frame increment is obtained by differencing its published heading. The other is our
yaw-only registration. Each is run with the Manhattan anchor off and on,
giving the four cells of Table~\ref{tab:rotctl}.

Without the anchor the two increment sources are comparable, at $0.967$\,m for
our registration and $0.864$\,m for the released estimator. With it both
improve, to $0.523$ and $0.551$\,m. Any incremental heading, learned or
geometric, accumulates a random walk, which Radarize inherits through
integration. The anchor supplies an absolute reference that keeps that
walk from growing. It lowers the mean error of both increment sources
on every fold, and its largest effect is on the worst case. The worst
sequence falls from $7.33$ to $2.45$\,m for the released estimator and from
$7.78$ to $1.99$\,m for registration. By platform, the gain concentrates on the
cart and handheld sequences, where the increments drift most. With the released
estimator the anchor lowers their error from $1.142$ to $0.490$\,m and from
$0.959$ to $0.603$\,m. On the robot sequences, whose increments drift least,
the error barely changes, from $0.539$ to $0.558$\,m. Every building
improves under both increment sources.

\subsection{Zero-Shot Deployment on Our Platform}
\label{sec:deploy}
\begin{figure}[t]\centering
\begin{tikzpicture}[lab/.style={font=\fontsize{9}{10.8}\selectfont, align=center, inner sep=1pt}]
\node[anchor=south west, inner sep=0] (img) at (0,0) {\includegraphics[height=54mm]{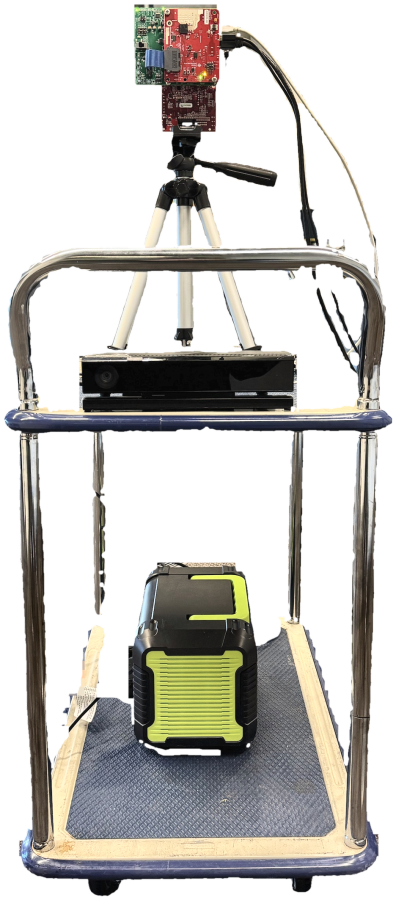}};
\begin{scope}[x={(img.south east)}, y={(img.north west)}]
\draw[red!75!black, dashed, line width=0.8pt, rounded corners=1pt] (0.411,0.998) rectangle (0.559,0.904);
\draw[red!75!black, line width=0.5pt] (0.559,0.951) -- (1.10,0.951) node[lab, text=red!75!black, anchor=west] {IWR1843BOOST\\radar};
\draw[blue!70!black, dashed, line width=0.8pt, rounded corners=1pt] (0.333,0.998) rectangle (0.421,0.904);
\draw[blue!70!black, line width=0.5pt] (0.333,0.951) -- (-0.10,0.951) node[lab, text=blue!70!black, anchor=east] {DCA1000EVM\\capture board};
\draw[black!70, dashed, line width=0.8pt, rounded corners=1pt] (0.264,0.902) rectangle (0.705,0.608);
\draw[black!70, line width=0.5pt] (0.264,0.744) -- (-0.10,0.744) node[lab, text=black!70, anchor=east] {tripod};
\draw[green!45!black, dashed, line width=0.8pt, rounded corners=1pt] (0.195,0.613) rectangle (0.754,0.540);
\draw[green!45!black, line width=0.5pt] (0.754,0.577) -- (1.10,0.577) node[lab, text=green!45!black, anchor=west] {Kinect v2\\RGB-D camera};
\draw[orange!80!black, dashed, line width=0.8pt, rounded corners=1pt] (0.319,0.377) rectangle (0.664,0.159);
\draw[orange!80!black, line width=0.5pt] (0.664,0.267) -- (1.10,0.267) node[lab, text=orange!80!black, anchor=west] {power station};
\draw[violet!80!black, dashed, line width=0.8pt, rounded corners=1pt] (0.006,0.728) rectangle (0.994,0.002);
\draw[violet!80!black, line width=0.5pt] (0.006,0.111) -- (-0.10,0.111) node[lab, text=violet!80!black, anchor=east] {push cart};
\end{scope}
\end{tikzpicture}
\caption{Our platform on a push cart.}
\label{fig:cart}
\end{figure}

Our platform, shown in Fig.~\ref{fig:cart}, carries a TI IWR1843BOOST evaluation
board, the same radar family as both datasets, and a TI DCA1000EVM capture
board on a tripod on a push cart. A portable power station supplies power, and the
capture board streams the raw ADC samples to a laptop. The radar uses the IQ1M
indoor configuration, with $64$ chirps per transmitter, $256$ samples and $50$\,ms
frames, so the networks trained on IQ1M run on it without retraining or
adaptation. A Kinect~v2 on the cart records color and depth, which we use only
for the camera reference below and to confirm where each loop ends.

We pushed the platform along twelve loops through the
corridors, glass-walled offices, halls and atrium of a university building.
The loops total $1.30$\,km and $28$\,min, with $47$--$176$\,m and $99$--$203$\,s per loop.
Appendix~\ref{app:zeroshot} lists Seq1--Seq12. Every network is the one trained
on IQ1M and is applied zero-shot. Radarize is the IQ1M-retrained pipeline of
Table~\ref{tab:iq1m}.

\paragraph{Metrics.} Each loop starts and ends at the same place, so its
accumulated drift can be measured without an external trajectory. We score
this \emph{loop drift} identically for all methods over the interval in which
the cart moves, meaning a speed of at least $0.4$\,m/s with $0.5$\,s margins.
It is the distance between the estimated end and start positions divided by
the estimated path length. A camera reference also scores the whole path. It is HorizonStream, a
streaming 3D reconstruction from RGB video~\citep{horizonstream2026}, run
offline on the Kinect~v2 color frames, with its translation scaled frame by
frame to the Kinect depth through point-to-plane ICP. We report the absolute
trajectory error against it after a rigid planar alignment. The reference itself has a loop-closure error of $2.6$--$9.7\%$ of the
path length, with a median of $4.8\%$.

\begin{table}[t]\centering
\caption{Zero-shot deployment on our platform, twelve loops. Radarize is retrained on IQ1M.}
\label{tab:deploy}
{\normalsize
\setlength{\tabcolsep}{2pt}
\begin{tabular*}{\linewidth}{@{\extracolsep{\fill}}l ccc}
\toprule
& \multicolumn{3}{c}{Loop drift (\%)} \\
\cmidrule(lr){2-4}
Method & median & mean & max \\
\midrule
Radarize & 8.0 & 11.0 & 24.9 \\
Registration only & 7.2 & 8.5 & 28.9 \\
\textbf{MARO} & \textbf{3.4} & \textbf{3.4} & \textbf{8.5} \\
\bottomrule
\end{tabular*}}
\end{table}

\begin{figure*}[t]\centering
\includegraphics[width=\textwidth]{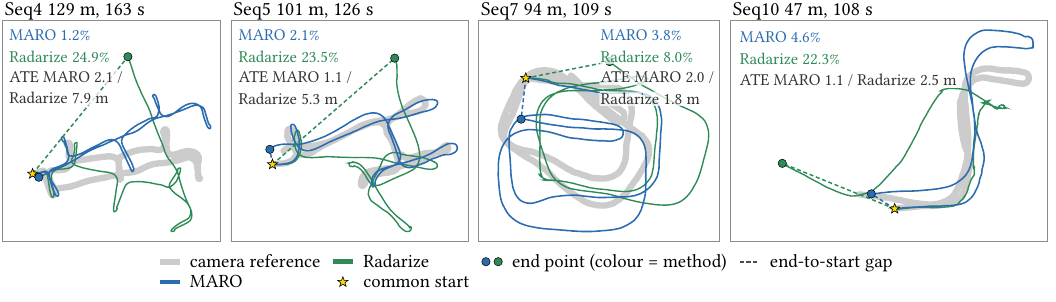}
\caption{Four of the twelve loops from a common start.}
\label{fig:deploy}
\end{figure*}

MARO transfers to the new platform and building without retraining, and Table~\ref{tab:deploy} summarizes the twelve loops. It returns to its start with a median loop drift of
$3.4\%$, compared with $7.2\%$ for the same chain without the anchor and $8.0\%$
for Radarize. Its drift is smaller than that of registration only on $10$ of the
$12$ loops, and smaller than that of Radarize on $10$ of the $12$. The anchor produces a reading on $99$--$100\%$ of the frames of every loop.
On Seq4, a $129$\,m loop, and
Seq5, a $101$\,m loop, Radarize ends $23$--$31$\,m from its start, while MARO ends within $2.2$\,m, as Fig.~\ref{fig:deploy} plots for four of the loops. Relative to the camera reference, MARO's median error is
$1.9$\,m and Radarize's $3.7$\,m, listed per loop in Table~\ref{tab:loops16}.

\subsection{Bounded Heading Drift}
\label{sec:drift}
\begin{figure}[t]\centering
\includegraphics[width=\columnwidth]{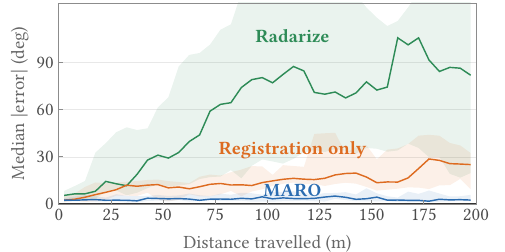}
\caption{Median start-relative heading error on IQ1M against distance, first 200\,m.}
\label{fig:headdist}
\end{figure}
We test the predictions P1 and P2 here. Over the 18 IQ1M traces, the
median start-relative heading error of MARO stays between $2.8^\circ$ and
$3.8^\circ$ in every $50$\,m window from $0$ to $250$\,m, while that of
registration alone grows from $8.6^\circ$ to $23.9^\circ$. Fig.~\ref{fig:headdist} plots both, and the retrained Radarize odometry, with bands for the interquartile range. The figure plots the first $200$\,m, which most traces cover. The anchor lowers the absolute
rotation error from $16.1^\circ$ to $4.4^\circ$ and, as P2 predicts, leaves the rotation error
over one meter of travel unchanged, at $1.82^\circ$ with it and $1.87^\circ$
without it.
Departures from the correct quadrant fall from
nine traces under registration alone and thirteen for the Radarize odometry
retrained on IQ1M to two under MARO in Table~\ref{tab:slips}. The two slips in $4.1$\,km, or one per $2$\,km, cover about $50$\,m or $1.2\%$ of the
distance traveled. A run leaves the quadrant when the running mean of its start-relative heading error over 51 frames exceeds $45^\circ$.
Appendix~\ref{sec:appendix-failure} analyzes both slips. On Radarize, quadrant departures
fall from $26$ of the $140$ fold-sequence pairs for the released odometry to
seven for MARO.

\begin{table}[t]\centering
\caption{Runs that leave the correct quadrant and the percentage of distance outside it. $^{a}$Retrained on IQ1M, released on Radarize.}
\label{tab:slips}
{\normalsize
\setlength{\tabcolsep}{2pt}
\begin{tabular*}{\linewidth}{@{\extracolsep{\fill}}l cc cc}
\toprule
& \multicolumn{2}{c}{IQ1M (18 traces)} & \multicolumn{2}{c}{Radarize (140 pairs)} \\
\cmidrule(lr){2-3}\cmidrule(lr){4-5}
Heading & runs & outside & runs & outside \\
\midrule
Radarize odometry$^{a}$ & 13 & 47.8\% & 26 & 9.0\% \\
Anchor only & 16 & 61.9\% & 105 & 43.8\% \\
Registration only & 9 & 14.4\% & 34 & 8.7\% \\
\textbf{MARO} & \textbf{2} & \textbf{1.2\%} & \textbf{7} & \textbf{1.8\%} \\
\bottomrule
\end{tabular*}}
\end{table} With a bounded heading the position error grows about in proportion to
the distance. Against the length of a path segment, its log-log slope is
$0.99$ for MARO and $1.29$ for registration alone.

\subsection{Robustness to Structure}
\label{sec:robust}
The anchor relies on two wall families being visible and orthogonal. We stress
both by editing the learned scans that both channels read, and report the mean
ATE over the 16 traces of \S\ref{sec:setup} on IQ1M, $1.11$\,m without an edit,
and the fold mean on Radarize. Both are means of the per-frame error, not RMSE.

\textbf{Missing walls.} Removing $50\%$ and $90\%$ of the points of one wall
family on IQ1M gives $1.17$ and $1.16$\,m, and removing $25\%$, $50\%$ and
$75\%$ of all points at random gives $1.09$, $1.14$ and $1.22$\,m. Removing a
whole family raises the error to $2.50$\,m, and two more traces then spend more
than $1\%$ of their frames outside the correct quadrant. The anchor tolerates
losing most of one wall family and needs only part of the second to hold the
heading.

\textbf{Non-orthogonal walls.} Shearing one wall family so that the families
meet at $80^\circ$, $70^\circ$ or $60^\circ$ raises the IQ1M error of MARO to
$1.52$, $2.40$ and $3.64$\,m, as Table~\ref{tab:robust} lists. Removing only the
points that the $30^\circ$ shear removes, without the skew, gives $1.29$\,m, so
the rise comes from the skew. With the fixed map the anchor keeps its benefit
while walls meet within about $20^\circ$ of a right angle, which covers the
frames measured in \S\ref{sec:motivation}.

\textbf{Extension: learned wall directions.} The $90^\circ$ assumption can be
relaxed without changing the rest of the chain. Writing the anchor as a
correlation of the scan's wall-orientation profile with a map of the building's
wall directions, MARO uses a fixed map with two directions $90^\circ$ apart. A
variant learns the map online, averaging the profiles of frames whose reading
agrees with the heading to within $10^\circ$. On sheared scans it holds the
error near its unedited level up to $20^\circ$ and reaches $1.60$\,m at
$30^\circ$ on IQ1M. On the unedited, orthogonal buildings the fixed map is more
accurate, so we keep it as the default.

\begin{table}[t]\centering
\caption{Mean ATE in meters, not RMSE, when one wall family is sheared: 16 traces on IQ1M, fold mean on Radarize.}
\label{tab:robust}
{\normalsize
\setlength{\tabcolsep}{3pt}
\begin{tabular*}{\linewidth}{@{\extracolsep{\fill}}c cc cc}
\toprule
& \multicolumn{2}{c}{IQ1M} & \multicolumn{2}{c}{Radarize} \\
\cmidrule(lr){2-3}\cmidrule(lr){4-5}
Skew & Fixed map & Learned map & Fixed map & Learned map \\
\midrule
$0^\circ$ & \textbf{1.11} & 1.24 & \textbf{0.52} & 0.61 \\
$10^\circ$ & 1.52 & \textbf{1.15} & \textbf{0.60} & 0.66 \\
$20^\circ$ & 2.40 & \textbf{1.07} & 0.87 & \textbf{0.75} \\
$30^\circ$ & 3.64 & \textbf{1.60} & 1.38 & \textbf{1.04} \\
\bottomrule
\end{tabular*}}
\end{table}

\subsection{Component Ablation}
\label{sec:abl}
\begin{table}[t]\centering
\caption{Component ablation on IQ1M, ATE (RMSE) in meters. $^{\dagger}$Mean over five draws, in which MARO gives 1.52.}
\label{tab:ablation}
{\normalsize
\begin{tabular}{lc}
\toprule
Variant & ATE, RMSE (m) \\
\midrule
\multicolumn{2}{l}{\textit{Heading channels}}\\
Registration only        & 6.04 \\
Anchor only              & 16.19 \\
Both (MARO)              & \textbf{1.50} \\
\midrule
\multicolumn{2}{l}{\textit{Occupancy front end}}\\
CFAR point cloud         & 7.53 \\
GRT occ2D                & \textbf{1.47} \\
Ours                     & 1.50 \\
\midrule
\multicolumn{2}{l}{\textit{Velocity source}}\\
CFAR + RANSAC least squares & 2.23$^{\dagger}$ \\
GRT vel                  & 1.72 \\
Ours                     & \textbf{1.50} \\
\bottomrule
\end{tabular}}
\end{table}

Table~\ref{tab:ablation} separates the three stages and tests D1 and D2. Registration alone drifts to $6.04$\,m, the anchor alone slips
between quadrants to $16.19$\,m, and together they reach $1.50$\,m. Neither
channel alone approaches that result. Registration supplies the quadrant and the
short-term accuracy, and the anchor bounds the drift. The other two
blocks show that the heading chain is modular. Two
independently trained occupancy front ends agree to within $0.03$\,m, and the
two learned velocity heads to within $0.22$\,m. The GRT rows use the released
heads of the single-chip radar foundation model GRT~\citep{grt2025}. The classical Doppler velocity, CFAR detections fitted
by RANSAC least squares~\citep{kellner2013}, serves almost as well. Its
per-frame error is $0.081$\,m/s, compared with $0.072$\,m/s for the learned head. Over
five draws MARO reaches $2.23$\,m with it and $1.52$\,m with the learned head. The difference comes
entirely from one trace near the quadrant boundary, cfa.3.fwd, and on the other
17 traces it is $0.04$\,m. Learning matters for the occupancy, where the CFAR
point cloud gives $7.53$\,m. A full SE(2) search on the same learned
occupancy, which registers translation as well and runs without point
subsampling, raises the error to $5.09$\,m with the anchor and $9.60$\,m without
it, against $1.47$\,m for MARO in that run, so position is better taken from
Doppler.

\paragraph{Detection-based anchor.} The single-detection reading of yaw-aided
RIO~\citep{doer2021yaw}, run with the radar alone, simply returns its prior, as L1 predicts. With
MARO's own heading as the prior its median error is $4.5^\circ$, the same as
with randomly rotated bearings. With an open-loop prior it is $20.7^\circ$.
The gridness reading on learned occupancy has a median error of $2.5^\circ$
without a prior.

\subsection{Sensitivity of the Constants}
\label{app:params}

We test the predictions P3 and P4 here. The fusion has two constants,
the gain $\alpha_f$ and the taper half-width. The chamfer truncation $\tau=0.6$\,m is close to the largest displacement of a true correspondence across the yaw window, which is $0.65$\,m for nine in ten scan points, and well below the median spacing of facing walls, which is $2.2$\,m.

\paragraph{Fusion gain (P4).} The error rises at both ends of the gain range, as
P4 predicts. On IQ1M it is $2.0$\,m at $\alpha_f=0.05$, where the anchor removes
registration drift too slowly, and $3.2$\,m at $0.45$, where a single
correction can cross a quadrant boundary. Between $0.10$ and $0.40$, a fourfold
range, the IQ1M error stays within $0.26$\,m of its best value and the mean over
the validation sequences of each Radarize fold within $0.29$\,m. We use
$\alpha_f=0.10$, at the low edge of the range, on both corpora. Selecting the
gain on each Radarize fold's validation sequences instead gives
$0.527$\,m on the test pairs, compared with $0.523$\,m for the fixed value.

\paragraph{The taper (P3).} Table~\ref{tab:taper} ablates the half-width on IQ1M
at the frozen gain, and each row matches one case of \S\ref{sec:formulation}.
A half-width of $60^\circ$ still produces a correction at the boundary that pushes the heading across it, and raises the worst
trace from $4.56$ to $6.22$\,m. A half-width of $30^\circ$ leaves a band of innovations that receive no
correction and raises it to $13.89$\,m. Removing the taper, the limit of an
infinite half-width, costs $0.87$\,m in the mean and triples the error on the
worst trace. On posner.1.fwd, with every other constant held, a fixed gain
leaves the trace outside the correct quadrant for $255$ of $343$\,m, while the
taper keeps it inside throughout. A hard innovation gate that discards readings that disagree with the heading by more than
$6$--$12^\circ$ performs even worse and raises the 16-trace mean from $1.11$ to $2.09$--$5.00$\,m.
The readings with large innovations are the ones that correct
accumulated registration drift.

\begin{table}[t]\centering
\caption{Taper ablation on IQ1M (P3), ATE (RMSE) in meters.}
\label{tab:taper}
\setlength{\tabcolsep}{6pt}
{\normalsize
\begin{tabular}{lcc}
\toprule
Fusion rule & mean & worst \\
\midrule
Taper $45^\circ$ (used) & $\mathbf{1.50}$ & $\mathbf{4.56}$ \\
Taper $60^\circ$        & $1.65$ & $6.22$ \\
Taper $30^\circ$        & $2.33$ & $13.89$ \\
Fixed gain, no taper    & $2.37$ & $13.60$ \\
\bottomrule
\end{tabular}}
\end{table}

\subsection{The Anchor with Other Heading Sources}
\label{sec:plugin}
We test D4 by giving the same anchor to three other heading sources on IQ1M.
Table~\ref{tab:ekfro} lists the results. The first is an extended Kalman filter built like that
of radar-inertial odometry~\citep{doer2020}, which propagates yaw with the
increments of the yaw-only registration in place of a gyroscope, with process
noise $\sigma_d$ per frame, and updates the ego velocity with the learned
Doppler velocity. The other two use the IMU that IQ1M records: the heading
integrated from its gyroscope, with the learned Doppler velocity, and EKF-RIO.
Each applies the anchor readings with the taper, as a complementary correction
with gain $0.03$ for the gyroscope and as a yaw update with $\sigma_a=2^\circ$ in
the filters.

The anchor lowers the error of every heading source. In the radar-only filter
it reaches $1.35$\,m with $\sigma_d=0.1^\circ$. With the noise declared before
any run, $\sigma_d=1^\circ$, the filter trusts the anchor too much and reaches
$4.47$\,m, because successive wall readings err together and the anchor must
enter with a low gain. With an IMU, the anchor lowers the error of gyroscope
heading from $1.28$ to $1.08$\,m and that of EKF-RIO from $1.30$ to $0.93$\,m.
It also keeps EKF-RIO unaffected by gyroscope bias up to $1^\circ$/s. A bias of $1^\circ$/s raises the
error of EKF-RIO to $15.8$\,m, while EKF-RIO with the anchor stays at $0.93$\,m.
Yaw-aided RIO~\citep{doer2021yaw}, the closest prior method, runs the same
EKF-RIO with its own wall reading, the single static detection that passes an
innovation gate and lies closest to the grid the filter predicts. In our
implementation it reaches $2.35$\,m, against $0.93$\,m for EKF-RIO with the
MARO anchor. Its gate rejects a third of the readings, and a few forward traces
dominate its mean. On the median trace it reaches $0.86$\,m, against
$0.79$\,m with the MARO anchor and $1.05$\,m with no anchor.
Without any inertial sensor, MARO is within $0.2$\,m of gyroscope heading when
both are run without point subsampling, at $1.47$\,m for MARO and $1.28$\,m for gyroscope heading.

\begin{table}[t]\centering
\caption{The MARO anchor on four heading sources, and yaw-aided RIO with its own wall reading, on IQ1M. ATE (RMSE) in meters. $^{\dagger}$Velocity from CFAR with RANSAC least squares.}
\label{tab:ekfro}
{\normalsize
\setlength{\tabcolsep}{3pt}
\begin{tabular}{l cc}
\toprule
Heading source & No anchor & MARO anchor \\
\midrule
Yaw-only registration & $6.04$ & $\mathbf{1.50}$ \\
Registration in an EKF, $\sigma_d=0.1^\circ$ & $6.00$ & $\mathbf{1.35}$ \\
Gyroscope & $1.28$ & $\mathbf{1.08}$ \\
EKF-RIO$^{\dagger}$ & $1.30$ & $\mathbf{0.93}$ \\
\midrule
Yaw-aided RIO~\citep{doer2021yaw}$^{\dagger}$ & \multicolumn{2}{c}{$2.35$} \\
\bottomrule
\end{tabular}}
\end{table}

\section{Related Work and Discussion}
\label{sec:related}

\textbf{Radar ego-velocity and radar-inertial odometry.}
Instantaneous ego-velocity from a single Doppler scan is
classical~\citep{kellner2013,kellner2014} and underpins most radar-inertial
systems~\citep{doer2020,kramer2020radarinertial,kim2025temporal}, and
milliEgo~\citep{lu2020milliego} fuses a single-chip radar with an IMU through
a learned network. Dense
formulations weight every range--Doppler cell instead of a thresholded
detection list~\citep{babgei2026dsw}, and UNRIO~\citep{unrio2026} couples a
learned velocity head with an IMU pose graph. These systems take the
orientation from the IMU. MARO uses the radar's ego velocity in the same way
and obtains an absolute heading from the radar itself.

\textbf{Radar odometry and single-chip heatmap odometry.}
Spinning radar~\citep{cen2018,barnes2020,adolfsson2021cfear,lisus2024doppler,adolfsson2022lidar,burnett2021we}
and 4D imaging radar~\citep{iriom2023,xu2025uncertainty,dbe2025,lu2023efficient}
deliver scans dense enough to align directly. A single-chip device has one
eight-element row, a beamwidth of about $14^\circ$ and a detection list of a
few dozen points, so only part of the wall structure remains after thresholding. Learning
geometry from the raw spectrum recovers that
structure~\citep{radarize2024,radarhd2023,sddiff2025,lu2020millimap}, and rotation estimated
from it is far more accurate than from detections, but it is integrated frame to frame. Radarize~\citep{radarize2024}, a full simultaneous localization and
mapping (SLAM) system, removes the accumulated error with a loop-closing back
end. MARO bounds the same error in odometry, without a map or a revisit, and can be the heading module of such a pipeline.

\textbf{Structural compasses.}
Recovering absolute orientation from man-made structure dates to the Manhattan
world of \citet{coughlan1999manhattan} and has aided pedestrian dead
reckoning~\citep{borenstein2010hde} and visual, visual-inertial and lidar
odometry~\citep{zhou2016divide,li2018monocular,zhang2019hierarchical,kim2018lowdrift,nguyen2006orthoslam},
in each case correcting a backbone that already tracks attitude from a
gyroscope or from dense frame-to-frame tracking. SoMaSLAM~\citep{somaslam2024}
resolves Manhattan directions on sparse range data by graph optimization over a
map. In radar, yaw-aided
radar-inertial odometry~\citep{doer2021yaw} takes the wall normal from single
detections and selects its quadrant with the inertial heading. MARO estimates
the wall direction from the whole learned occupancy scan and selects the
quadrant with registration of the same scan, so structure is the only absolute
heading source. Appendix~\ref{app:related} compares these designs.

\textbf{Discussion.} Several directions build on MARO. First, buildings that
are not laid out on one orthogonal grid. On synthetically skewed scans,
learning the building's wall directions online keeps the IQ1M error near its
unedited level for skews up to $20^\circ$ (\S\ref{sec:robust}), much as the Atlanta world
generalizes the Manhattan world to several dominant
directions~\citep{schindler2004atlanta}. The next step is to test this on real
buildings with oblique wings, curved walls or several grids, and to switch
between the fixed and the learned map from how well the scans fit two
orthogonal families. Second, detecting and recovering from quadrant slips. A
slip needs registration drift or a persistently biased reading, and the two
IQ1M slips, analyzed in Appendix~\ref{sec:appendix-failure}, show both causes.
In a lobby whose walls lie beyond the occupancy range the scan empties, and
taking the most probable cells when few exceed the threshold could restore the
reading. Beside a curved wall at arm's length the reading is biased, which an
unstable or flat gridness peak can flag. Such reading-quality measures can
weight each reading, a persistent disagreement between registration and the
anchor can flag a slip after it happens, and a revisit can restore the
reference $\varphi_0$. Third, while the cart stands still with few returns,
registration can introduce spurious heading changes, which a zero-velocity
hold could remove. Fourth,
\S\ref{sec:plugin} shows that the anchor already lowers the error of radar-inertial odometry by $28\%$ and
keeps it unaffected by gyroscope bias up to $1^\circ$/s, so it can serve
radar-inertial systems built on low-cost IMUs. Finally, our platform
reference is a camera reconstruction that closes its loops to a few percent of
the path, and an inertial or lidar reference would measure the absolute error
on our recordings more accurately.

\section{Conclusion}

Single-chip radar odometry drifts because Doppler gives only translation, so heading must come from
integrating rotation increments. MARO shows that indoor walls can stop that drift with the radar alone. A wall direction estimated from learned occupancy is absolute but ambiguous
modulo $90^\circ$, yaw-only registration is continuous but drifts, and a
correction whose gain vanishes at the ambiguity boundary combines the two. On
IQ1M the heading error stops growing, as the analysis predicts, and MARO is the
most accurate of the radar-only methods we evaluate on every held-out trace. On Radarize, replacing only the heading
module of the released pipeline lowers its error by $39\%$, and on IQ1M the same
anchor lowers the error of radar-inertial odometry from $1.30$ to $0.93$\,m. On twelve loops from our own platform the same
chain runs zero-shot with networks trained on IQ1M, with a median drift of
$3.4\%$ of the path. On synthetically skewed scans, learning the
wall directions online keeps the IQ1M error near its unedited level for skews up to $20^\circ$.

\bibliographystyle{ACM-Reference-Format}
\bibliography{references}

\appendix
\section{Notation}
\label{app:notation}
Table~\ref{tab:notation} lists the symbols of \S\ref{sec:motivation}--\S\ref{sec:eval}.
\begin{table}[H]
  \centering
  \caption{Notation.}
  \label{tab:notation}
  \setlength{\tabcolsep}{3pt}
  \begin{tabular*}{\columnwidth}{@{}l@{\extracolsep{\fill}}p{0.62\columnwidth}@{}}
    \toprule
    Symbol & Meaning\\
    \midrule
    \multicolumn{2}{@{}l}{\emph{Sensing and motion}}\\
    $k$ & radar frame index\\
    $r$, $\vartheta$ & range and bearing of a static reflector\\
    $(v_x,v_y)$, $\hat{\mathbf v}_k$ & ego velocity in the body frame and its estimate\\
    $\omega$ & yaw rate\\
    $(x_k,y_k,\theta_k)$ & planar pose: position and heading in the world frame\\
    $P_k$ & occupancy scan, points above the probability threshold\\
    $M$ & four-fold wall orthogonality of a lidar frame\\
    $\phi_i$, $a_i$ & normal and weight of a lidar wall point\\
    \midrule
    \multicolumn{2}{@{}l}{\emph{Heading}}\\
    $\Delta_k$, $\hat\Delta_k$, $u_k$ & true heading increment, registered increment and its error\\
    $\bar\theta_k$, $\tilde\theta_k$ & constant-turn prior and registered heading\\
    $\mathcal M_k$, $N$ & rolling map and the number of scans it holds\\
    $\delta_k^\star$, $\delta_{\max}$ & registration yaw offset and its search bound\\
    $\mathrm C_\tau$, $\tau$, $d(p,\mathcal M)$ & truncated chamfer cost, truncation, nearest-map-point distance\\
    $\varphi_k^\star$ & wall direction of $P_k$ in the body frame, in $[0^\circ,90^\circ)$\\
    $n_x$, $n_y$, $b$ & histograms of the derotated scan on the two axes, bin index\\
    $\varphi_0$ & Manhattan reference, wall direction in the world frame\\
    $w_k$ & anchor reading error\\
    $\mathrm w_{90}$ & wrap of an angle to $[-45^\circ,45^\circ)$\\
    $e_k$ & wrapped innovation between anchor and registered heading\\
    $\alpha_f$, $g(e)$, $h$ & fusion gain, taper and taper half-width\\
    \midrule
    \multicolumn{2}{@{}l}{\emph{Analysis and filter}}\\
    $\varepsilon_k$ & heading error\\
    $\sigma_u$, $\sigma_w$ & standard deviations of $u_k$ and $w_k$\\
    $\sigma_d$, $\sigma_a$, $\rho_k$ & filter process noise, anchor noise, anchor residual\\
    \bottomrule
  \end{tabular*}
\end{table}

\section{Failure Cases}
\label{sec:appendix-failure}

\begin{figure*}[t]\centering
\includegraphics[width=0.9\textwidth]{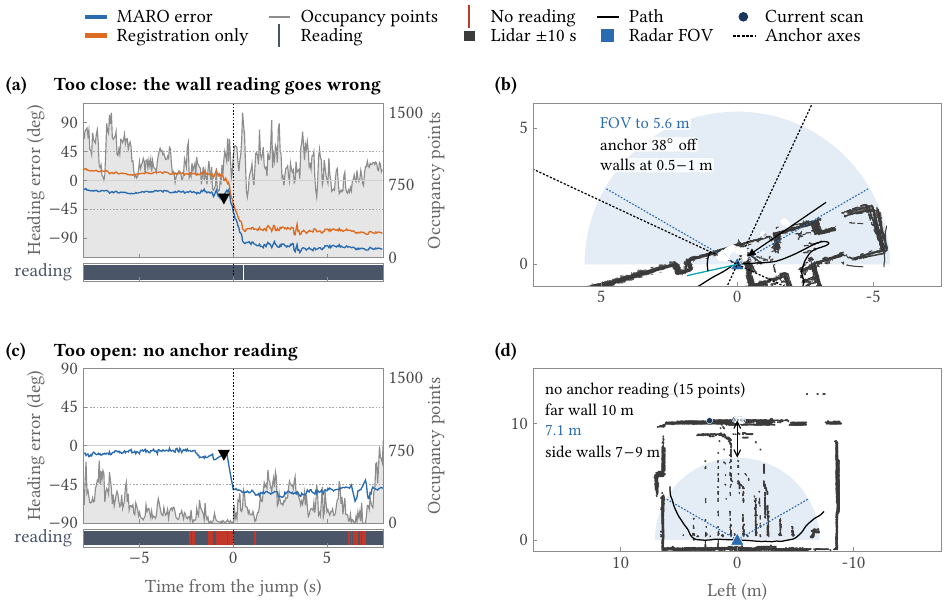}
\caption{The two IQ1M slips: too close (top) and too open (bottom). Registration only is drawn in (a) only.}
\label{fig:slip}
\end{figure*}

The remaining failure is a quadrant slip. The heading crosses into one of
the four directions the $90^\circ$-periodic gridness admits, and the estimate
continues with a rotated heading. On IQ1M two of the eighteen held-out traces slip. These are
cfa.3.lat, the worst trace of
Table~\ref{tab:iq1m} at $4.56$\,m, for $41$\,m of $207$\,m, and posner.a.lat at $2.49$\,m, for
$9$\,m of $256$\,m. On Radarize
seven of the $140$ fold-sequence pairs slip. The slips do not occur where walls
are less orthogonal, since the lidar orthogonality $M$ around both IQ1M slips is
$1.1$ times the trace median. They do not occur in fast turns ($9$--$13^\circ$/s) either. They occur
where the radar cannot perceive usable walls for about a second, in three forms, of
which Fig.~\ref{fig:slip} shows the two on IQ1M. In Fig.~\ref{fig:slip}, panels (a) and (c) plot the heading error around each jump, with time zero where the error first exceeds $45^\circ$, together with the occupancy points per scan and whether the anchor has a reading. Panels (b) and (d) show the lidar slice accumulated over $\pm10$\,s in the radar frame, with the radar's field of view and its occupancy $0.5$\,s before the jump.

\paragraph{Too close.} On cfa.3.lat the radar is in a stairwell beside a smooth
curved wall with a handrail at arm's length. The occupancy is concentrated on that wall,
within $0.5$--$0.7$\,m. At that range returns also carry antenna leakage and sidelobes,
and a $1^\circ$ rotation moves a point by less than $1$\,cm. The anchor reads
the walls about $38^\circ$ off and registration fails in the same second, so
both channels err the same way.

\paragraph{Too open.} On posner.a.lat the radar crosses a lobby of about
$17\times10$\,m whose walls lie beyond the $7.1$\,m range at which the radar
returns occupancy on that trace. The occupancy falls to a few dozen points or fewer for
$1.2$\,s, the anchor gives no reading, and the registration increments drift by
$-45^\circ$. Over the 18
traces, occupancy stays below $50$ points for $0.5$\,s or more only in this
lobby (five episodes, $3.5$\,s in all). During them the anchor reads on $7\%$ of
frames, and within $2$\,s the heading moves by a median of $17^\circ$, against
$1.5^\circ$ in windows of the same trace and length with enough points.

\paragraph{One wall only.} The Radarize sequence bot\_sc\_4thfloor\_0 is a walk
along a nearly straight corridor. The scan where the heading crosses holds
$180$ points on a single wall direction, so nothing in view fixes the second
axis of the grid, and the reading is applied at full weight. The estimate ends
$3.6$\,m from the reference.

\section{Comparison with Related Methods}
\label{app:related}
\begin{table}[h]\centering
\caption{Structure-aided heading in related work.}
\label{tab:related}
\setlength{\tabcolsep}{3pt}
\resizebox{\columnwidth}{!}{%
\begin{tabular}{@{}l l l l@{}}
\toprule
Work & Sensors & Structure from & Quadrant from \\
\midrule
Heuristic drift elim.~\citep{borenstein2010hde,jimenez2012mihde} & IMU (magn.) & walking direction & gyroscope, compass \\
Manhattan VO~\citep{kim2018lowdrift,zhou2016divide} & RGB-D & planes, lines & frame tracking \\
Manhattan SLAM~\citep{nguyen2006orthoslam,jeong2023linear} & lidar, laser & lines, planes & scan tracking \\
SoMaSLAM~\citep{somaslam2024} & sparse range & lines & graph optimization \\
Yaw-aided RIO~\citep{doer2021yaw,doer2022xrio} & radar, IMU & radar detections & gyroscope \\
Radarize~\citep{radarize2024} & radar & none (integrates) & -- \\
MARO & radar & learned occupancy & registration \\
\bottomrule
\end{tabular}}
\end{table}

\section{Our Platform: All Loops}
\label{app:zeroshot}
\begin{figure*}[h]\centering
\includegraphics[width=\textwidth]{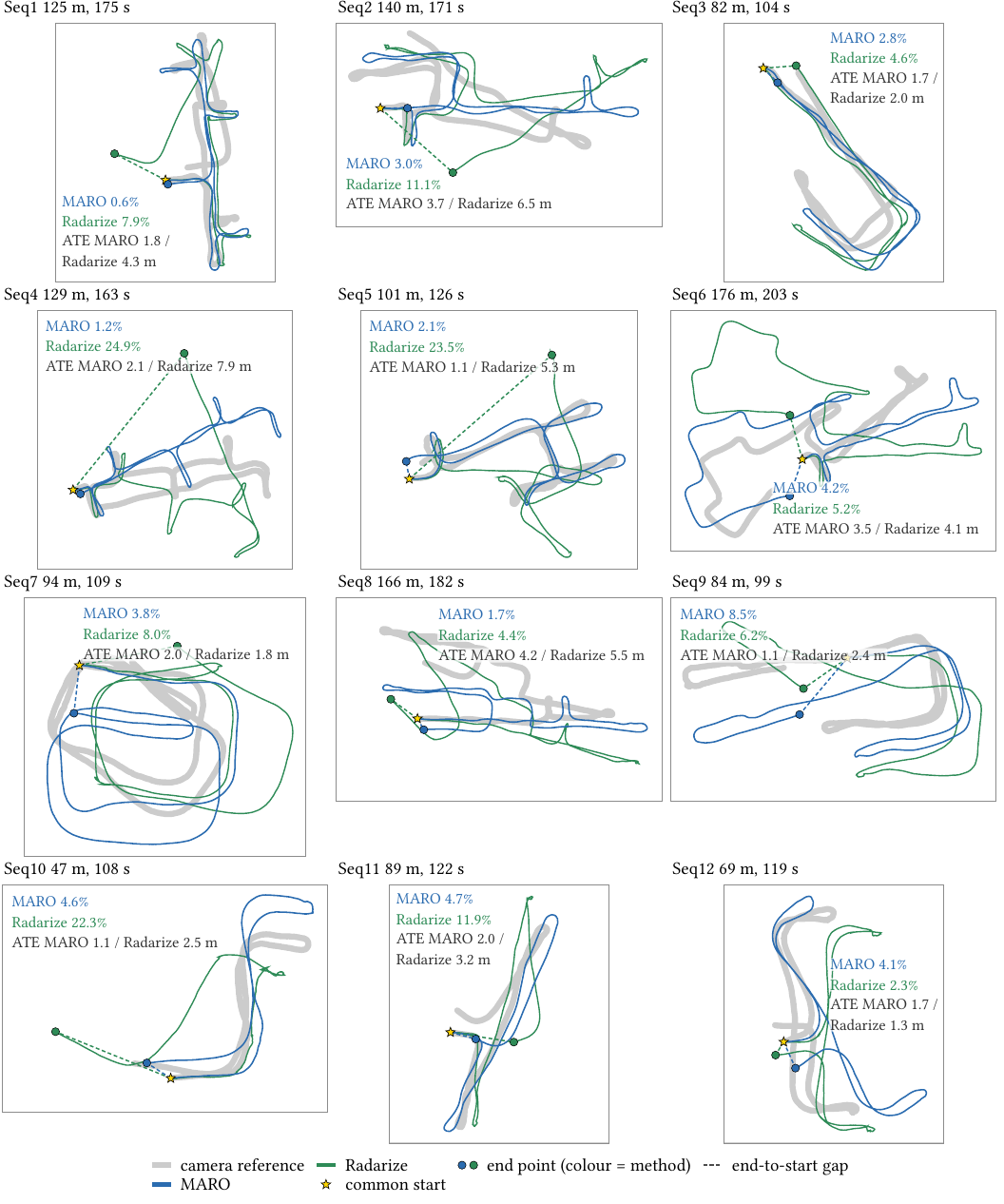}
\caption{All twelve loops from a common start.}
\label{fig:loops16}
\end{figure*}

Table~\ref{tab:loops16} lists the twelve loops and the metrics of
\S\ref{sec:deploy}, and Fig.~\ref{fig:loops16} shows every loop with the
camera reference. Seq9 ends a few meters beyond its start, with the first and last
frames looking along the same corridor from different points. This affects the
loop drift of all methods equally.

\begin{table}[h]\centering
\caption{All twelve loops. Reg.: registration only. Rz.: Radarize.}
\label{tab:loops16}
{\normalsize
\setlength{\tabcolsep}{2.4pt}
\begin{tabular}{l rr ccc cc}
\toprule
& & & \multicolumn{3}{c}{Drift (\%)} & \multicolumn{2}{c}{ATE (m)} \\
\cmidrule(lr){4-6}\cmidrule(lr){7-8}
& m & s & MARO & Reg. & Rz. & MARO & Rz. \\
\midrule
Seq1 & 125 & 175 & \textbf{0.6} & 3.2 & 7.9 & \textbf{1.82} & 4.34 \\
Seq2 & 140 & 171 & \textbf{3.0} & 9.7 & 11.1 & \textbf{3.69} & 6.53 \\
Seq3 & 82 & 104 & \textbf{2.8} & 13.0 & 4.6 & \textbf{1.71} & 1.98 \\
Seq4 & 129 & 163 & \textbf{1.2} & 2.1 & 24.9 & \textbf{2.07} & 7.91 \\
Seq5 & 101 & 126 & \textbf{2.1} & 5.6 & 23.5 & \textbf{1.07} & 5.25 \\
Seq6 & 176 & 203 & 4.2 & \textbf{0.9} & 5.2 & \textbf{3.55} & 4.13 \\
Seq7 & 94 & 109 & 3.8 & \textbf{1.2} & 8.0 & 2.01 & \textbf{1.76} \\
Seq8 & 166 & 182 & \textbf{1.7} & 5.1 & 4.4 & \textbf{4.21} & 5.46 \\
Seq9 & 84 & 99 & 8.5 & 8.8 & \textbf{6.2} & \textbf{1.06} & 2.40 \\
Seq10 & 47 & 108 & \textbf{4.6} & 11.8 & 22.3 & \textbf{1.07} & 2.45 \\
Seq11 & 89 & 122 & \textbf{4.7} & 28.9 & 11.9 & \textbf{2.01} & 3.18 \\
Seq12 & 69 & 119 & 4.1 & 11.4 & \textbf{2.3} & 1.72 & \textbf{1.34} \\
\bottomrule
\end{tabular}}
\end{table}

\clearpage

\end{document}